\documentclass[11pt]{article}

\usepackage[preprint]{acl}
\usepackage{times}
\usepackage{latexsym}
\usepackage[T1]{fontenc}
\usepackage[utf8]{inputenc}
\usepackage{microtype}
\usepackage{inconsolata}
\usepackage{amsmath}
\usepackage{amssymb}
\usepackage{amsthm}
\usepackage{booktabs}
\usepackage{graphicx}
\usepackage{xcolor}
\usepackage{enumitem}
\usepackage{xspace}
\usepackage{tikz}
\usetikzlibrary{arrows.meta,calc,positioning}
\usepackage{algorithm}
\usepackage{algpseudocode}

\newtheorem{proposition}{Proposition}
\newcommand{\method}{\textup{\textsc{Placebo}}\xspace}
\newcommand{\D}{\widehat\Delta}

\title{Did That Step Matter? Placebo-Controlled Discovery of Pivotal Steps in
Language Model Reasoning}

\author{
    Yuxuan Gu$^{1}$, Zihan Lu$^{2}$,
    Jinbo Hao$^{3}$, Bowen Xu$^{3}$, Jiayi Shen$^{2}$ \\
    $^{1}$Nanjing University of Posts and Telecommunications \\
    $^{2}$Jiangsu University,
    $^{3}$Jiangsu Ocean University \\
    \texttt{guyuxuan@njupt.edu.cn},
    \texttt{\{luzihan,shenjiayi9\}@ujs.edu.cn} \\
    \texttt{\{Jinbohao23,xubowen\}@jou.edu.cn}
}

\begin{document}
\maketitle

\begin{abstract}
Selective test-time search branches at pivotal steps of a reasoning trace,
found by comparing short probes continued from the original step and from an
alternative.  With few probes, the usual plug-in divergence between the two
answer histograms is positive even without any effect, and more so when the
answers are already diverse, so uncertain but inconsequential steps look
pivotal.  We answer the title's question with a placebo-controlled test.
\method scores a step by an unbiased kernel discrepancy between the two arms'
answers, zero in expectation without an effect, and compares it with placebo
splits that relabel the probes, which gives an exact $p$-value for any number
of probes.  Benjamini--Hochberg selection across a trace's checkpoints bounds
the share of branches at steps that did not matter, and traces without
discoveries get fresh samples.  With Qwen2.5-7B on MATH, GSM8K, Blocksworld,
and HumanEval, \method reaches 79.9\% average accuracy, against 79.0\% for
plug-in scores (paired 95\% CI $[+0.2,+1.7]$), with 7\% fewer tokens and 1.7 instead of 3 branches per trace.
On checkpoints without an effect, it rejects 4.7\% at the 5\% level, against
18.9\% for a tuned plug-in threshold, and 82\% of its branch points are true
pivots.
\end{abstract}

\section{Introduction}
\label{sec:intro}

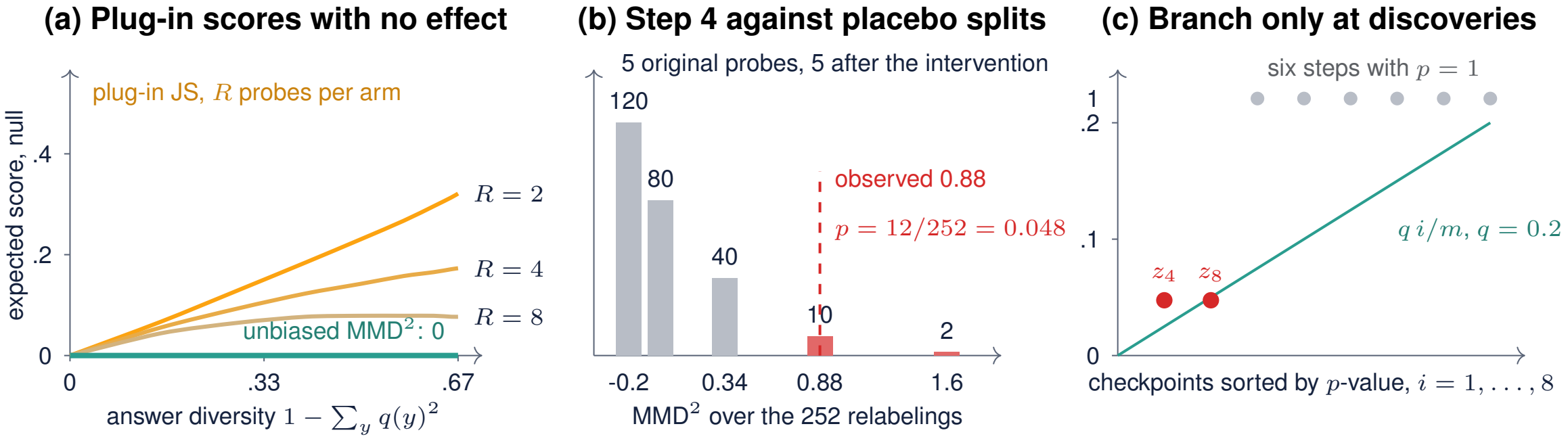
\begin{figure*}[t]
\centering
\resizebox{\textwidth}{!}{\definecolor{pNavy}{HTML}{14213D}
\definecolor{pOrange}{HTML}{FCA311}
\definecolor{pTeal}{HTML}{2A9D8F}
\definecolor{pRed}{HTML}{D62828}
\definecolor{pGray}{HTML}{B8BDC6}
\begin{tikzpicture}[font=\sffamily\small,
  lab/.style={font=\sffamily\scriptsize, text=pNavy},
  ttl/.style={font=\sffamily\bfseries\small, anchor=west}]
%% (a)
\node[ttl] at (-0.4,3.75) {(a) Plug-in scores with no effect};
\draw[pNavy!70, ->] (0,0.3) -- (4.25,0.3);
\draw[pNavy!70, ->] (0,0.3) -- (0,3.25);
\foreach \x/\t in {0/0,2/.33,4/.67}{\draw[pNavy!70] (\x,0.3) -- (\x,0.24); \node[lab, anchor=north] at (\x,0.25) {\t};}
\foreach \y/\t in {0/0,0.2/.2,0.4/.4}{\draw[pNavy!70] (0,{0.3+\y/0.5*2.6}) -- (-0.06,{0.3+\y/0.5*2.6}); \node[lab, anchor=east] at (-0.05,{0.3+\y/0.5*2.6}) {\t};}
\node[lab, anchor=north] at (2.1,-0.05) {answer diversity $1-\sum_yq(y)^2$};
\node[lab, rotate=90] at (-0.55,1.75) {expected score, null};
\draw[pOrange, line width=1.2pt] plot[smooth] coordinates {(0.00,0.30) (0.94,0.65) (1.75,0.98) (2.43,1.26) (3.00,1.50) (3.44,1.69) (3.75,1.84) (3.93,1.93) (4.00,1.97)};
\node[lab, anchor=west] at (4.02,1.97) {$R=2$};
\draw[pOrange!70!pGray, line width=1.2pt] plot[smooth] coordinates {(0.00,0.30) (0.94,0.59) (1.75,0.79) (2.43,0.94) (3.00,1.04) (3.44,1.12) (3.75,1.16) (3.93,1.19) (4.00,1.20)};
\node[lab, anchor=west] at (4.02,1.20) {$R=4$};
\draw[pOrange!40!pGray, line width=1.2pt] plot[smooth] coordinates {(0.00,0.30) (0.94,0.53) (1.75,0.64) (2.43,0.70) (3.00,0.71) (3.44,0.71) (3.75,0.71) (3.93,0.70) (4.00,0.70)};
\node[lab, anchor=west] at (4.02,0.70) {$R=8$};
\draw[pTeal, line width=1.6pt] (0,0.30) -- (4.0,0.30);
\node[lab, text=pTeal!80!black, anchor=south east] at (4.0,0.33) {unbiased MMD$^2$: 0};
\node[lab, text=pOrange!80!black, anchor=west] at (0.1,3.0) {plug-in JS, $R$ probes per arm};
%% (b)
\begin{scope}[xshift=5.4cm]
\node[ttl] at (-0.3,3.75) {(b) Step 4 against placebo splits};
\draw[pNavy!70, ->] (0,0.3) -- (4.2,0.3);
\draw[pNavy!70, ->] (0,0.3) -- (0,3.25);
\fill[pGray] (0.23,0.3) rectangle (0.49,2.70);
\node[lab, anchor=south] at (0.36,2.70) {120};
\fill[pGray] (0.56,0.3) rectangle (0.82,1.90);
\node[lab, anchor=south] at (0.69,1.90) {80};
\fill[pGray] (1.22,0.3) rectangle (1.48,1.10);
\node[lab, anchor=south] at (1.35,1.10) {40};
\fill[pRed!70] (2.20,0.3) rectangle (2.46,0.50);
\node[lab, anchor=south] at (2.33,0.50) {10};
\fill[pRed!70] (3.51,0.3) rectangle (3.77,0.34);
\node[lab, anchor=south] at (3.64,0.34) {2};
\draw[pRed, thick, dashed] (2.33,0.3) -- (2.33,2.2);
\node[lab, text=pRed, anchor=south west] at (2.35,1.9) {observed 0.88};
\node[lab, text=pRed, anchor=west] at (2.35,1.6) {$p=12/252=0.048$};
\node[lab, anchor=north] at (0.36,0.25) {-0.2};
\node[lab, anchor=north] at (1.35,0.25) {0.34};
\node[lab, anchor=north] at (2.33,0.25) {0.88};
\node[lab, anchor=north] at (3.64,0.25) {1.6};
\node[lab, anchor=north] at (2.1,-0.05) {MMD$^2$ over the 252 relabelings};
\node[lab, anchor=west] at (0.15,3.3) {5 original probes, 5 after the intervention};
\end{scope}
%% (c)
\begin{scope}[xshift=10.8cm]
\node[ttl] at (-0.3,3.75) {(c) Branch only at discoveries};
\draw[pNavy!70, ->] (0,0.3) -- (4.2,0.3);
\draw[pNavy!70, ->] (0,0.3) -- (0,3.25);
\foreach \y/\t in {0/0,0.1/.1,0.2/.2}{\draw[pNavy!70] (0,{0.3+\y*12}) -- (-0.06,{0.3+\y*12}); \node[lab, anchor=east] at (-0.05,{0.3+\y*12}) {\t};}
\draw[pTeal, thick] (0,0.3) -- ({8*0.48},{0.3+0.2*12});
\node[lab, text=pTeal!80!black, anchor=north west] at (2.75,1.85) {$q\,i/m$, $q=0.2$};
\fill[pRed] (0.48,0.87) circle (2.4pt);
\node[lab, text=pRed, anchor=south] at (0.48,0.93) {$z_4$};
\fill[pRed] (0.96,0.87) circle (2.4pt);
\node[lab, text=pRed, anchor=south] at (0.96,0.93) {$z_8$};
\fill[pGray] (1.44,2.95) circle (2pt);
\fill[pGray] (1.92,2.95) circle (2pt);
\fill[pGray] (2.40,2.95) circle (2pt);
\fill[pGray] (2.88,2.95) circle (2pt);
\fill[pGray] (3.36,2.95) circle (2pt);
\fill[pGray] (3.84,2.95) circle (2pt);
\node[lab, anchor=north] at (2.1,0.25) {checkpoints sorted by $p$-value, $i=1,\dots,8$};
\node[lab, text=pGray!50!black, anchor=south] at (2.64,3.0) {six steps with $p=1$};
\node[lab, anchor=east] at (-0.05,2.95) {1};
\end{scope}
\end{tikzpicture}}
\caption{\method on the toy examples of Appendix~\ref{app:example}.  \textbf{(a)}~With no
effect at all, the expected plug-in Jensen--Shannon divergence between two answer
histograms of $R$ probes each grows with the diversity of the answers, to 0.32 for $R=2$;
the unbiased kernel discrepancy has expectation zero.  \textbf{(b)}~For step~4, five probes
continue the original step and five an alternative.  Its discrepancy, 0.88, is reached by 12
of the 252 relabelings of the ten probes, so $p=0.048$.  \textbf{(c)}~The eight checkpoints of
the trace sorted by $p$-value against the Benjamini--Hochberg line at $q=0.2$: the second
$p$-value lies under the line, so steps 4 and 8 are discoveries and receive the branches; the
other six have $p=1$.}
\label{fig:overview}
\end{figure*}

Inference-time compute improves reasoning when it is spent where it matters
\citep{wang2023self,snell2025scaling,brown2024large}.  Tree- and graph-structured search reuses
prefixes and evaluates partial states \citep{yao2023tree,hao2023reasoning,besta2024graph}, SWAP
plans over an entailment graph with a learned world model \citep{xiong2025deliberate}, and MLR
alternates a planner with an executor \citep{xiong2026enhancing}.  Within one trace, a selective
search can branch only at a few steps.  Entropy-gated methods branch at uncertain tokens
\citep{li2026entropy,zhu2026dissecting}, and counterfactual importance, measured by replacing a
step with an alternative and rolling the reasoning forward, identifies steps whose change moves
the answer \citep{bogdan2025thought}.

Measured online with a token budget, counterfactual importance rests on very few probes: a
handful of short continuations from the original step and from its alternatives, each ending in
a provisional answer.  The usual score compares the two answer histograms by a divergence such
as Jensen--Shannon.  With so few samples, this plug-in score is biased upward, and its bias is
not uniform: if the original step's continuations already disagree among themselves, two small
histograms will differ even when the alternative changes nothing.  With one probe per arm, the
expected plug-in divergence under no effect is $\log2$ times the probability that two answers
differ (Proposition~\ref{prop:bias}).  The score thus mixes the effect of a step with the answer
uncertainty around it, which is the confound that counterfactual scores are meant to avoid
(Figure~\ref{fig:overview}a), and nothing says how large a score must be before a branch is
justified.

We present \method, which turns the choice of branch points into a placebo-controlled test.
First, it measures the effect of a step by an unbiased U-statistic estimate of the maximum mean
discrepancy between the answer distributions of the two arms \citep{gretton2012kernel}.  With the
exact-match kernel, this is the squared distance between the answer distributions, estimated from
pairwise agreements within and across the arms, and its expectation is exactly zero when the
alternative has no effect, however diverse the answers.  Second, it compares the observed
discrepancy with \emph{placebo splits}: random relabelings of the pooled probes into two arms,
which is how the data look when the alternative acts as a placebo.  The rank of the
observed value gives an exact $p$-value for any number of probes (Figure~\ref{fig:overview}b).
Third, it tests all checkpoints of a trace at once with the Benjamini--Hochberg procedure
\citep{benjamini1995controlling}, so that the expected share of branches spent on steps that did
not matter is at most a chosen level $q$, and the number of branch points adapts to the trace:
a trace without discoveries receives fresh samples (Figure~\ref{fig:overview}c).

With Qwen2.5-7B-Instruct on MATH, GSM8K, Blocksworld, and HumanEval, \method reaches 79.9\% average accuracy at
17.6K tokens per problem, against 79.0\% at 18.9K for branching by the plug-in score with the same probes, and branches
at 1.7 checkpoints per trace instead of three.  On checkpoints whose intervention has no effect, the placebo test rejects
at its nominal rate, while a plug-in threshold tuned for 5\% rejects 18.9\%, and 82\% of \method's branch points are pivots
by an oracle estimated from complete continuations.

Our contributions are:
\begin{itemize}[leftmargin=*,nosep]
  \item \textbf{An unbiased effect score.}  A kernel discrepancy between answer distributions with
  an unbiased estimator, which is zero in expectation without an effect, in place of plug-in
  divergences whose null bias grows with answer diversity.
  \item \textbf{Placebo splits.}  A permutation test that gives an exact $p$-value for the effect of
  a step with any number of probes, valid without assumptions on the answer distribution.
  \item \textbf{FDR-controlled branching.}  Benjamini--Hochberg selection of branch points across the
  checkpoints of a trace, which bounds the expected share of spurious branches and lets the number
  of branches, including none, follow the evidence.
  \item \textbf{Answer kernels.}  Kernels for numeric tolerance, equivalence classes, and program test
  outcomes, which extend pivot discovery from exact-match answers to code generation.
\end{itemize}

\section{Preliminaries}
\label{sec:prelim}

\paragraph{Traces and interventions.}
A model produces a draft trace $z=(z_1,\dots,z_T)$ for a problem $x$ with answer $y=g(z)$.  An
intervention operator $A(\tilde z_t\mid x,z_{<t},z_t)$ proposes an admissible alternative to step $t$,
one that plays the same role, such as a different equation, case split, or subgoal, and a
compatibility filter rejects alternatives that contradict the prefix.  A \emph{probe} from a prefix is
a short continuation of at most $H$ tokens that ends in a provisional answer.

\paragraph{Two arms.}
For a checkpoint $t$, the original arm continues $z_{\le t}$ and has answer distribution $q^0_t$; the
intervention arm draws an alternative $\tilde z_t\sim A$ for each probe and continues
$(z_{<t},\tilde z_t)$, with answer distribution $q^1_t$, the mixture over alternatives.  Step $t$ has an
effect if $q^1_t\ne q^0_t$.  This notion is relative to the model and the intervention operator and
makes no claim that the trace describes the model's computation
\citep{pearl2009causality,turpin2023unfaithful,lanham2023faithfulness}.

\section{\method}
\label{sec:method}

\subsection{An Unbiased Effect Score}
\label{sec:score}

Let $k$ be a kernel on answers with $0\le k\le1$ and $k(y,y)=1$, and let $a_1,\dots,a_{n_0}$ and
$b_1,\dots,b_{n_1}$ be the provisional answers of the two arms.  The effect of step $t$ is the squared
maximum mean discrepancy
\begin{equation}
\begin{aligned}
  \Delta_t={}&\mathbb E\,k(Y^0,Y^{0\prime})+\mathbb E\,k(Y^1,Y^{1\prime})\\
  &-2\,\mathbb E\,k(Y^0,Y^1),
\end{aligned}
  \label{eq:mmd}
\end{equation}
with independent draws $Y^0,Y^{0\prime}\sim q^0_t$ and $Y^1,Y^{1\prime}\sim q^1_t$, and \method estimates it by
\begin{equation}
\begin{aligned}
  \D_t={}&\frac{\sum_{i\ne i'}k(a_i,a_{i'})}{n_0(n_0-1)}+\frac{\sum_{j\ne j'}k(b_j,b_{j'})}{n_1(n_1-1)}\\
  &-\frac{2\sum_{i,j}k(a_i,b_j)}{n_0n_1}.
\end{aligned}
\label{eq:ustat}
\end{equation}
With the exact-match kernel $k(y,y')=\mathbf 1[y=y']$, $\Delta_t=\sum_y(q^0_t(y)-q^1_t(y))^2$, and $\D_t$
compares how often two probes agree within each arm with how often they agree across the arms.
Excluding the pairs $i=i'$ and $j=j'$ is what removes the bias: an answer always agrees with itself,
and counting those pairs is what makes a plug-in score positive without any effect.  The estimate can
be negative, which happens when the arms agree with each other more than they agree internally.

\subsection{Placebo Splits}
\label{sec:placebo}

If step $t$ has no effect, the $n_0+n_1$ probe answers are exchangeable: each is an independent draw
from the same distribution, whichever arm produced it.  \method therefore compares $\D_t$ with its
values under relabelings of the pooled answers into two arms of sizes $n_0$ and $n_1$, each a
\emph{placebo split}.  When the $\binom{n_0+n_1}{n_0}$ relabelings are few, it enumerates them and sets
$p_t$ to the share whose discrepancy is at least $\D_t$; otherwise it draws $B$ relabelings uniformly
and uses $p_t=(1+\#\{b:\D^{(b)}_t\ge\D_t\})/(1+B)$ \citep{phipson2010permutation}.  The test needs no
assumption on the answer distribution, no asymptotics, and no calibration set.

\subsection{FDR-Controlled Branching}
\label{sec:bh}

A trace has $m$ candidate checkpoints, each with its own probes and $p$-value.  \method sorts them,
$p_{(1)}\le\dots\le p_{(m)}$, finds the largest $i$ with $p_{(i)}\le qi/m$, and declares the checkpoints with
the $i$ smallest $p$-values \emph{discoveries} \citep{benjamini1995controlling}.  The expansion budget of
the trace is divided among the discoveries in proportion to their $\D_t$, so a strong discovery can receive several
branches.  If there is no discovery, the
trace shows no detectable pivot, and its budget goes to fresh independent drafts instead.  Expanded
continuations are tested again at their own checkpoints.  Completed leaves are clustered by the task's answer
kernel; each cluster is weighted by its number of leaves times the verifier's probability that it is correct,
and the highest-scoring leaf of the heaviest cluster is returned.

\paragraph{Where the budget goes.}
A round of \method on a trace spends three kinds of tokens: the probes of its checkpoints, the expansions at
its discoveries, and, for traces without discoveries, fresh drafts.  Probes are the only fixed cost: with $m$
checkpoints and $n_0+n_1$ probes of at most $H$ tokens each, a trace spends at most $m(n_0+n_1)H$ probe tokens,
whether or not anything is discovered.  Everything else follows the test: a discovery with a larger $\D_t$
receives a larger share of the expansion budget, a trace with one discovery concentrates its budget there, and
a trace with none spends it on independent drafts, which is the cheapest way to obtain new evidence when no
single step can be shown to matter.  Continuations expanded at a discovery are themselves traces, and their
later checkpoints are tested in the next round with fresh probes, so a pivot that appears only after an earlier
change can still be found.  Algorithm~\ref{alg:placebo} summarizes one round.

\begin{algorithm}[t]
\caption{One round of \method for a trace.}
\label{alg:placebo}
\small
\begin{algorithmic}[1]
\For{each checkpoint $t$ of the trace}
  \State draw $n_0$ probes from $z_{\le t}$ and $n_1$ probes after alternatives $\tilde z_t\sim A$
  \State $\D_t\gets$ Eq.~\ref{eq:ustat};\ $p_t\gets$ rank of $\D_t$ among placebo splits
\EndFor
\State $\mathcal D\gets$ Benjamini--Hochberg discoveries at level $q$
\If{$\mathcal D=\emptyset$} spend the budget on fresh drafts
\Else\ expand each $t\in\mathcal D$ with budget $\propto\D_t$
\EndIf
\end{algorithmic}
\end{algorithm}

\subsection{Answer Kernels}
\label{sec:kernels}

The kernel sets which answer changes count as effects.  The exact-match kernel suits problems with
canonical answers.  For numeric answers, the Laplace kernel $k(y,y')=e^{-|y-y'|/s}$ treats nearby values
as similar; for answers with many surface forms, a canonicalizer maps answers to equivalence classes and
the kernel matches classes.  For code, a probe ends in a program, and the kernel compares the programs'
outcomes on $u$ tests, $k(y,y')=\frac1u\sum_{l\le u}\mathbf 1[o_l(y)=o_l(y')]$, an average of exact-match
kernels, so a step is pivotal when changing it changes which tests pass.  Each of these kernels is
positive definite with values in $[0,1]$, which is all the analysis below needs.

\begin{table*}[t]
\centering
\small
\setlength{\tabcolsep}{5pt}
\begin{tabular}{lrrrrrrr}
\toprule
Method & MATH & GSM8K & Blocksworld & HumanEval & Average & Eq.\ tokens & Branches/trace \\
\midrule
Direct generation & 64.8 & 86.2 & 78.0 & 61.0 & 72.5 & 4.3K & 0 \\
Self-consistency & 69.4 & 89.0 & 83.2 & 67.1 & 77.2 & 31.5K & -- \\
Uniform tree search & 71.4 & 90.0 & 85.0 & 69.5 & 79.0 & 31.8K & 3.0 \\
Entropy-selected branching & 70.8 & 89.8 & 84.6 & 68.9 & 78.5 & 20.8K & 3.0 \\
Plug-in JSD & 71.6 & 90.3 & 85.2 & 69.0 & 79.0 & 18.9K & 3.0 \\
Unbiased MMD, top-3 & 72.0 & 90.5 & 85.6 & 69.5 & 79.4 & 18.4K & 3.0 \\
\method & 72.6 & 90.9 & 86.1 & 70.1 & 79.9 & 17.6K & 1.7 \\
\bottomrule
\end{tabular}
\caption{Accuracy (\%) with Qwen2.5-7B-Instruct, mean 7B-equivalent tokens per problem, and expanded branches
per trace; HumanEval reports pass@1.  Paired 95\% intervals for the average: $+0.9$ $[+0.2,+1.7]$ against plug-in JSD and
$+0.5$ $[-0.1,+1.1]$ against unbiased MMD, top-3.  Plug-in JSD and unbiased MMD use the same probes as \method; they branch at their three highest-scoring
checkpoints, while \method branches at its Benjamini--Hochberg discoveries.}
\label{tab:main}
\end{table*}

\section{Analysis}
\label{sec:analysis}

Proofs are in Appendix~\ref{app:proofs}.

\begin{proposition}[Bias of plug-in scores]
\label{prop:bias}
Suppose step $t$ has no effect, $q^1_t=q^0_t=q$.  With one probe per arm, the plug-in Jensen--Shannon
divergence of the two answer histograms has expectation $\log2\,(1-\sum_yq(y)^2)$.  For any number of
probes per arm, its expectation is positive whenever $q$ is not a point mass, while
$\mathbb E\,\D_t=\Delta_t=0$.
\end{proposition}

\noindent
The plug-in score therefore ranks a step with diverse but unchanged answers above a step with a small
real effect and concentrated answers; Figure~\ref{fig:overview}a shows that the bias decreases with more
probes but remains large for the few probes a budget allows.

\begin{proposition}[Exact placebo test]
\label{prop:valid}
If step $t$ has no effect, then $\Pr[p_t\le\alpha]\le\alpha$ for every $\alpha\in[0,1]$, both for exhaustive
relabelings and for $B$ random relabelings.
\end{proposition}

\begin{proposition}[False discovery rate]
\label{prop:fdr}
Given the draft, if the probes of different checkpoints are drawn independently, Benjamini--Hochberg
selection at level $q$ has an expected share of discoveries without an effect of at most $qm_0/m\le q$,
where $m_0$ is the number of checkpoints without an effect.  Under arbitrary dependence among the
$p$-values, level $q/\sum_{i\le m}1/i$ gives the same guarantee.
\end{proposition}

\noindent
Every discovery is a checkpoint at which \method spends expansion budget, so the proposition bounds the
expected share of that budget spent at steps that did not matter.  The guarantee is conditional on the
draft and holds for any answer distribution and any kernel.

\begin{proposition}[Separation]
\label{prop:power}
With $n$ probes per arm and $\bar n=\lfloor n/2\rfloor$, for every $\varepsilon>0$,
$\Pr[\D_t\le\Delta_t-\varepsilon]\le e^{-\varepsilon^2\bar n/8}$ and
$\Pr[\D_t\ge\Delta_t+\varepsilon]\le e^{-\varepsilon^2\bar n/8}$.
\end{proposition}

\noindent
A step with effect $2\varepsilon$ and a step without effect are separated at the level $\varepsilon$ once
$n\gtrsim16\varepsilon^{-2}\log(1/\beta)$ probes per arm, with failure probability $\beta$ on each side.  The
discrepancy is measured in the kernel's units, so a step that moves a quarter of the answer mass from
one answer to another has $\Delta_t=2\cdot0.25^2=0.125$ under the exact-match kernel.

\begin{proposition}[Attainable discoveries]
\label{prop:min}
With $n_0=n_1=n$ and exhaustive relabelings, the smallest attainable $p$-value is $2/\binom{2n}{n}$; with $B$ random
relabelings it is $1/(B+1)$.  Benjamini--Hochberg at level $q$ over $m$ checkpoints can make $r\ge1$ discoveries only if
the smallest attainable $p$-value is at most $qr/m$.
\end{proposition}

\noindent
The count is exact because $\D_t$ does not change when the two arms are swapped, so the observed split and its
mirror image always tie.  With three probes per arm, $\binom63=20$ and no $p$-value is below $0.1$, so at $q=0.2$ over
eight checkpoints a discovery requires at least four checkpoints at that $p$-value; with five probes, $\binom{10}5=252$ and
the smallest $p$-value, $0.008$, is below the first threshold, $0.025$, so a single strong checkpoint can be discovered.
This is a design rule for the number of probes rather than a statistical accident, and Section~\ref{sec:ablation} shows its
effect on recall.

\paragraph{Cost.}
Probing costs $(n_0+n_1)H$ tokens per checkpoint, as for plug-in scores with the same probes.  The
statistic needs $O((n_0+n_1)^2)$ kernel evaluations, and the placebo test $B$ times as many, which is
negligible next to generation for the probe counts we use.

\section{Experiments}
\label{sec:experiments}

\subsection{Setup}
\label{sec:setup}

\paragraph{Models, tasks, and budget.}
The generator is Qwen2.5-7B-Instruct and the verifier Qwen2.5-14B-Instruct \citep{yang2024qwen25}.  We
evaluate on MATH-500 \citep{hendrycks2021math}; 500 GSM8K test problems drawn once with a fixed seed
\citep{cobbe2021training}; 500 Blocksworld problems from PlanBench, balanced over plan depths 3 to 7; and all 164
problems of HumanEval \citep{chen2021evaluating}.  Development sets of 256 problems come from the MATH and GSM8K
training sets, from separate Blocksworld problems, and, for HumanEval, from MBPP; $q$, $n$, $H$, and kernel parameters
are chosen on them only, never on the test sets.  Three seeds jointly control the sampling of drafts, probes,
alternatives, and branch continuations, the generated HumanEval test inputs, and the random relabelings used when
$n>5$; data splits, checkpoint positions, and model weights are fixed.  Each problem
has a budget of 32K 7B-equivalent tokens, $T_{\mathrm{eq}}=T_{\mathrm{gen}}+2(T_{\mathrm{ver,in}}+T_{\mathrm{ver,out}})$, so each
token of the 14B verifier counts as two; prefix-cached positions are counted once, when their key--value state is
first computed, and all methods are charged for every token, including probes.

\paragraph{Traces and checkpoints.}
The generator first writes a complete draft, which is split into steps at line breaks, equations, and explicit
subgoals; steps that only format, restate the problem, or state the final answer are removed.  A trace has at most 8
checkpoints; longer traces are thinned to 8 positions spaced evenly along the trace.  Each intervention-arm probe draws
its own alternative step from a prompt that asks for a different step in the same reasoning role, and the 14B model
checks that the alternative is compatible with the prefix, resampling it up to three times.

\paragraph{Configuration.}
Appendix~\ref{app:config} collects the configuration and the definitions of all metrics.  Each arm has $n_0=n_1=5$
probes of at most $H=128$ tokens, sampled at temperature 0.7 with top-$p$ 0.95, all 252 placebo splits are enumerated,
and branch points are selected at level $q=0.20$, so one round of probing costs at most $8\cdot10\cdot128=10{,}240$ probe
tokens per trace.  A full branch expansion has at most 768 tokens.  The two arms use independent sampling noise: the
key--value states of shared prefixes are cached, but no random numbers are shared between probes.  Answers are compared with exact
class kernels: on MATH, after symbolic normalization and a SymPy equivalence check; on GSM8K, as normalized
rational numbers without units or formatting; and on Blocksworld, by the terminal state that a plan reaches in
the simulator, so valid plans with the same end state are equivalent.  On HumanEval, the test-outcome kernel of
Section~\ref{sec:kernels} compares programs on $u=8$ generated inputs, where an outcome is a return value, an
exception, or a timeout; the official hidden tests are used only for the final evaluation.  The Laplace kernel is
not used in the main runs.  Paired 95\% confidence intervals come from 10,000 problem bootstraps stratified by task,
which keep the three seeds of each problem together and average them before the macro average.

\paragraph{Baselines.}
\emph{Direct generation} samples one trace and \emph{self-consistency} votes over independent samples
\citep{wang2023self}.  All branching methods share the same draft, the same checkpoints, the same intervention
generator, the same probe answers, the same continuation generator and verifier, the same answer selection, and the
same budget, and differ only in which checkpoints they branch at.  The baselines expand three: \emph{uniform tree
search} at checkpoints spaced evenly along the trace, \emph{entropy-selected branching} at the steps of highest mean
token entropy \citep{li2026entropy}, \emph{plug-in JSD} at the checkpoints of highest Jensen--Shannon divergence between
the empirical answer distributions of the two arms, and \emph{unbiased MMD top-3} at the checkpoints of highest $\D_t$,
which isolates the score from the test.  \method branches at its discoveries, whose number adapts to the trace.

\paragraph{Pivot labels.}
Pivot labels are used only for analysis, never in search.  On a diagnostic subset of 200 problems each from MATH,
GSM8K, and Blocksworld and all of HumanEval, each arm of a checkpoint is continued 64 times to completion, and $\Delta_t$
is estimated with the task's kernel.  A checkpoint is an \emph{oracle pivot} if $\Delta_t\ge0.10$ and \emph{null} if
$\Delta_t\le0.02$; checkpoints in between are ambiguous and left out of precision and recall.

\paragraph{Null checkpoints.}
For the calibration test, a strictly null checkpoint is built by drawing ten independent probes from the same original
prefix and labeling five of them, at random, as the intervention arm.  Both arms then come from the same distribution,
which makes an exact check of uniformity possible.

\subsection{Main Results}
\label{sec:main}

Table~\ref{tab:main} gives the results.  \method is the most accurate method on all four tasks, at 79.9 on average,
against 79.4 for the unbiased score without the test, 79.0 for the plug-in score and for uniform tree search, and 78.5
for entropy-selected branching.  It also uses the fewest tokens of the search methods, 17.6K per problem, and expands
1.7 branches per trace instead of 3.0, at 1.3 discovered checkpoints on average.  Of its 17.6K tokens, 10.4K go to alternatives
and probes, 3.2K to branch expansions, 1.1K to fresh drafts for traces without discoveries, 1.4K to the initial draft, and 1.5K to
the verifier, about 0.75K native tokens of the 14B model (Table~\ref{tab:budget}).  Against self-consistency, it gains 2.7 points with 44\% fewer tokens.  The
two parts of the method contribute separately: replacing the plug-in divergence with the unbiased discrepancy, at the
same probes and three branches, gains 0.4 points, and deciding branches by the placebo test and Benjamini--Hochberg
instead of a fixed top three gains another 0.5 points while spending fewer tokens.  On HumanEval, where answers are
compared by their test outcomes, \method reaches 70.1 against 69.0 for the plug-in score.  Paired over problems, the gain over
the plug-in score is $+0.9$ points with a 95\% interval of $[+0.2,+1.7]$, which excludes zero; the gain over the unbiased score
with a fixed top three is $+0.5$ with an interval of $[-0.1,+1.1]$, which does not, so the test's contribution to accuracy is
not established at this sample size, while its savings in branches and tokens are.

\subsection{Null Calibration}
\label{sec:null}

\begin{figure}[t]
\centering
\includegraphics[width=\columnwidth]{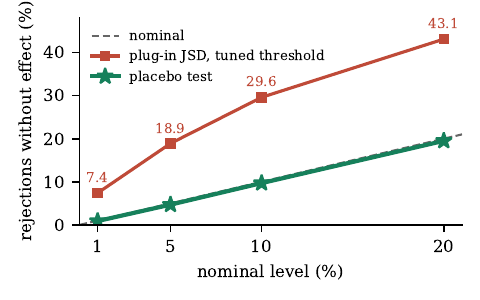}
\caption{Share of 10,000 strictly null checkpoints that are rejected, against the nominal level; both arms of a null
checkpoint are probes from the same original prefix.  The plug-in JSD uses thresholds tuned on a development set for each level.  Values
are in Table~\ref{tab:sweeps}.}
\label{fig:null}
\end{figure}

Figure~\ref{fig:null} tests both scores on 10,000 strictly null checkpoints (Table~\ref{tab:sweeps}).  The
placebo test rejects 0.9\%, 4.7\%, 9.7\%, and 19.5\% of them at nominal levels of 1\%, 5\%, 10\%, and 20\%, within half a
point of the nominal level, as Proposition~\ref{prop:valid} requires.  The plug-in divergence, with thresholds tuned on a
development set to the same levels, rejects 7.4\% to 43.1\%, and its false positives rise with the diversity of the original
answers, the bias of Proposition~\ref{prop:bias}: a threshold that suits checkpoints with concentrated answers is too low for
checkpoints with diverse ones.

\begin{figure*}[t]
\centering
\includegraphics[width=0.85\textwidth]{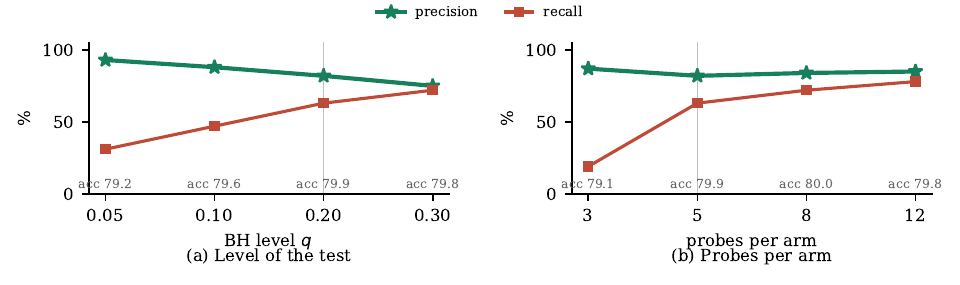}
\caption{Precision and recall of discoveries against oracle pivots as \textbf{(a)}~the Benjamini--Hochberg level $q$ and
\textbf{(b)}~the number of probes per arm vary; labels give the average accuracy, and vertical lines mark the defaults.  Values,
with branches and tokens, are in Table~\ref{tab:sweeps}.}
\label{fig:sweeps}
\end{figure*}

\subsection{Pivot Discovery}
\label{sec:discovery}

\begin{table}[t]
\centering
\small
\setlength{\tabcolsep}{3pt}
\begin{tabular}{lrrrr}
\toprule
Method & Precision & Recall & F1 & FDR \\
\midrule
Entropy & 44\% & 61\% & 51\% & 56\% \\
Plug-in JSD & 56\% & 69\% & 62\% & 44\% \\
Unbiased MMD, top-3 & 65\% & 67\% & 66\% & 35\% \\
\method, $q=0.20$ & 82\% & 63\% & 71\% & 17.6\% \\
\bottomrule
\end{tabular}
\caption{Selected checkpoints against oracle pivots, which have $\Delta_t\ge0.10$ when estimated from 64 complete
continuations per arm.  FDR is the realized share of selected checkpoints that are not oracle pivots.}
\label{tab:pivot}
\end{table}

Table~\ref{tab:pivot} compares selected checkpoints with oracle pivots.  \method's discoveries are oracle pivots 82\% of the
time, against 65\% for the unbiased score with a fixed top three, 56\% for the plug-in score, and 44\% for entropy, and its
realized discovery FDR, 17.6\%, is below the level $q=0.20$, as Proposition~\ref{prop:fdr} requires.  The price is recall:
\method finds 63\% of the oracle pivots, against 69\% for the plug-in score, because it does not branch at steps whose evidence
is weak; its F1 is still the highest, 71\%.  About 38\% of the traces have no discovery, 23\% have one, 19\% two, 12\% three, and 8\% four or more
(Table~\ref{tab:budget}); traces without a discovery spend their budget on fresh drafts, which is where the token savings of
Table~\ref{tab:main} come from.  The realized FDR stays below $q$ on every task, from 15.8\% on GSM8K to 19.1\% on MATH
(Table~\ref{tab:budget}, bottom).

\subsection{Frozen-Lattice Diagnosis}
\label{sec:lattice}

\begin{table}[t]
\centering
\small
\setlength{\tabcolsep}{3.5pt}
\begin{tabular}{lrrr}
\toprule
Method & Reachability & Accuracy & Gap \\
\midrule
Entropy & 79.7 & 78.5 & 1.2 \\
Plug-in JSD & 80.4 & 79.0 & 1.4 \\
MMD, top-3 & 81.0 & 79.4 & 1.6 \\
\method & 81.7 & 79.9 & 1.8 \\
\bottomrule
\end{tabular}
\caption{Post-selection reachability, the share of problems for which a correct leaf exists among the continuations of
the selected checkpoints on a frozen candidate lattice, against actual accuracy, averaged over the four tasks (\%).}
\label{tab:lattice}
\end{table}

Table~\ref{tab:lattice} separates selection from aggregation on a frozen lattice of candidate continuations.  The checkpoints
that \method selects make a correct leaf reachable for 81.7\% of problems, more than any other selection rule, so its gain
comes from choosing where to branch.  The gap between reachability and accuracy, the loss of the final vote, grows slightly
with better selection, from 1.2 points for entropy to 1.8 for \method, so improving aggregation is the remaining
opportunity.

\subsection{Ablations}
\label{sec:ablation}

\begin{table}[t]
\centering
\small
\setlength{\tabcolsep}{3pt}
\begin{tabular}{lrrr}
\toprule
Kernel & Precision & Recall & pass@1 \\
\midrule
Exact program string & 78\% & 17\% & 67.8 \\
Canonicalized AST & 75\% & 34\% & 69.0 \\
Test outcomes, $u=2$ & 73\% & 46\% & 69.5 \\
Test outcomes, $u=4$ & 78\% & 55\% & 69.9 \\
Test outcomes, $u=8$ & 81\% & 60\% & 70.1 \\
Test outcomes, $u=16$ & 82\% & 63\% & 70.2 \\
\bottomrule
\end{tabular}
\caption{Answer kernels on HumanEval: precision and recall of discoveries against oracle pivots on all 164 problems, with the
oracle-pivot definition of Section~\ref{sec:setup}, and pass@1.  The row with $u=8$ is the main setting.}
\label{tab:kernel}
\end{table}

\paragraph{Answer kernels.}
The kernel decides which answer changes count as effects (Table~\ref{tab:kernel}).  Comparing programs as strings finds almost
no effects, a recall of 17\%, because two probes rarely write the same program even when they behave alike; canonicalized syntax
trees double the recall to 34\%.  Comparing test outcomes on generated inputs finds what changes behavior: recall grows from 46\%
with two inputs to 60\% with eight, with precision between 73\% and 81\%, and pass@1 from 69.5 to 70.1.  Sixteen inputs add 0.1 point of pass@1,
so eight are the default.

\paragraph{Level and probes.}
The level $q$ trades precision for recall (Figure~\ref{fig:sweeps}a, Table~\ref{tab:sweeps}): from $q=0.05$ to $0.30$, precision falls
from 93\% to 75\% and recall rises from 31\% to 72\%, with 0.5 to 2.4 branches per trace.  Accuracy peaks at $q=0.20$, 79.9, and is
79.8 at $q=0.30$, so branching more beyond that level does not pay.  With three probes per arm, only 20 placebo splits exist, so no
$p$-value is below $2/20=0.1$, and by Proposition~\ref{prop:min} Benjamini--Hochberg at $q=0.2$ over eight checkpoints can
reject only when at least four checkpoints reach it;
recall is 19\% (Figure~\ref{fig:sweeps}b), the limitation noted under Limitations.  Five probes raise recall to 63\%, eight to
72\%, and twelve to 78\%, at 17.6K, 22.4K, and 29.6K tokens.  Eight probes are best by 0.1 point, 80.0 against 79.9, at 27\% more tokens,
so five are the default.

\section{Related Work}
\label{sec:related}

\paragraph{Test-time search.}
Chain-of-thought prompting exposes intermediate steps \citep{wei2022chain}, self-consistency votes over
independent samples \citep{wang2023self}, and repeated sampling and compute-optimal allocation scale
inference \citep{brown2024large,snell2025scaling}.  Tree of Thoughts, Reasoning via Planning, and Graph of
Thoughts search over partial states \citep{yao2023tree,hao2023reasoning,besta2024graph}; SWAP plans over an
entailment graph \citep{xiong2025deliberate}, and MLR separates planning from execution
\citep{xiong2026enhancing}.
Outcome and process verifiers score candidates and steps \citep{cobbe2021training,lightman2023verify}.
\method decides where within a trace such search should branch.

\paragraph{Where to branch.}
Entropy-gated branching and GUARD route by token uncertainty \citep{li2026entropy,zhu2026dissecting}.
Thought Anchors measures the counterfactual importance of reasoning sentences by resampling after a
replaced sentence \citep{bogdan2025thought}, and SelfCheckGPT uses disagreement between samples to detect
hallucinations \citep{manakul2023selfcheckgpt}.  Counterfactual scores of this kind compare answer
distributions by plug-in divergences; \method makes the comparison unbiased and decides branches by a test
with error control.

\paragraph{Two-sample testing and multiple testing.}
The maximum mean discrepancy and its unbiased U-statistic estimate are the basis of kernel two-sample
tests \citep{gretton2012kernel,hoeffding1948class}, permutation $p$-values are exact under exchangeability
\citep{phipson2010permutation}, and the Benjamini--Hochberg procedure controls the false discovery rate
under independence, with a logarithmic correction under arbitrary dependence
\citep{benjamini1995controlling,benjamini2001control}.  We use them to decide where a language model's
reasoning should branch.

\section{Conclusion}
\label{sec:conclusion}

A step matters if changing it changes the answer, and with a handful of probes, the plug-in comparison of
answers cannot tell that apart from answers that were uncertain anyway.  \method measures the change with
an unbiased discrepancy, judges it against placebo splits of the same probes, and branches only at steps
that survive a false-discovery-rate test across the trace, with answer kernels that carry the test from
exact answers to programs.  It is more accurate than plug-in and entropy-based branching on all four tasks while
branching less and spending fewer tokens.

\section*{Limitations}

The test is relative to the intervention operator: a step whose alternatives are all paraphrases has no
detectable effect even if a better alternative exists.  The false-discovery guarantee concerns steps
without an effect on short-probe answers; a step whose effect appears only in complete continuations is
missed when probes are too short, and short-probe answers can differ from final answers.  With very few
probes, the smallest attainable $p$-value limits how many checkpoints can be discoveries at a given level,
so the number of probes and the level $q$ must be chosen together.

\bibliography{refs}

\newpage
\appendix

\section{Worked Example}
\label{app:example}

\paragraph{Panel (a).}
Answers are drawn from $q=(1-e,e/2,e/2)$ for $e$ from 0 to $2/3$, which moves the answer diversity
$1-\sum_yq(y)^2$ from 0 to $0.67$.  Enumerating all histograms gives the expected plug-in Jensen--Shannon
divergence between two arms of $R$ probes with no effect: at diversity 0.67 it is 0.321 for $R=2$, 0.174 for
$R=4$, and 0.076 for $R=8$, and at diversity 0.5 it is 0.230, 0.143, and 0.079.  The expectation of $\D_t$ is zero
throughout.

\paragraph{Panel (b).}
At step~4, the original arm answers 7, 7, 7, 7, 9 and the intervention arm 12, 12, 12, 7, 12.  Within the original
arm, 6 of the 10 pairs agree; within the intervention arm, also 6 of 10; across the arms, 4 of the 25 pairs agree.
Equation~\ref{eq:ustat} gives $\D_4=0.6+0.6-2\cdot0.16=0.88$.  Of the 252 relabelings of the ten answers into two
arms of five, 120 give $-0.20$, 80 give $-0.02$, 40 give $0.34$, 10 give $0.88$, and 2 give $1.60$, so
$p_4=12/252=0.048$.  The plug-in Jensen--Shannon divergence of the two histograms is 0.443.  For contrast, at a checkpoint whose
arms answer 7, 9, 12, 7, 9 and 9, 12, 7, 9, 7, which have the same answer frequencies, $\D_t=-0.32$ and $p_t=1$, so the
step is not pursued.

\paragraph{Panel (c).}
The trace has $m=8$ checkpoints; steps 4 and 8 have $p=0.048$ and the other six $p=1$.  At $q=0.2$, the thresholds
$qi/m$ are $0.025,0.05,\dots,0.2$.  The smallest $p$-value exceeds 0.025, but the second, 0.048, is below 0.05, so the
largest $i$ with $p_{(i)}\le qi/m$ is 2, and steps 4 and 8 are discoveries.

\section{Proofs}
\label{app:proofs}

\paragraph{Proposition~\ref{prop:bias}.}
With one probe per arm, the two histograms are point masses at answers $Y,Y'$, independent draws from $q$.  If
$Y=Y'$, the divergence is zero; otherwise the mixture puts mass $1/2$ on each answer and the divergence is
$\frac12\log2+\frac12\log2=\log2$.  Hence the expectation is $\log2\Pr[Y\ne Y']=\log2(1-\sum_yq(y)^2)$.  For more
probes, the divergence is nonnegative and zero exactly when the two histograms coincide; if $q$ is not a point
mass, the histograms differ with positive probability, so the expectation is positive.  For $\D_t$, each term of
Equation~\ref{eq:ustat} averages kernel values of distinct, independent answers, so its expectation is the
corresponding term of Equation~\ref{eq:mmd}, and $\Delta_t=0$ when $q^0_t=q^1_t$.

\paragraph{Proposition~\ref{prop:valid}.}
Without an effect, the pooled answers are independent and identically distributed, so their joint distribution
is invariant under permutations, and the observed split is equally likely to be any of the relabelings.  The rank
of $\D_t$ among the values of all relabelings is then uniform up to ties, which makes the exhaustive $p$-value
super-uniform.  For random relabelings, the observed split and the $B$ random ones are exchangeable, and the
$p$-value with the added one is super-uniform \citep{phipson2010permutation}.

\paragraph{Proposition~\ref{prop:fdr}.}
Given the draft, each checkpoint's $p$-value is a function of its own probes, which are drawn independently of the
other checkpoints' probes, so the $p$-values are independent, and those of checkpoints without an effect are
super-uniform by Proposition~\ref{prop:valid}.  The Benjamini--Hochberg procedure then has false discovery rate at
most $qm_0/m$ \citep{benjamini1995controlling}, and its version at level $q/\sum_i1/i$ has the same bound under
arbitrary dependence \citep{benjamini2001control}.

\paragraph{Proposition~\ref{prop:power}.}
$\D_t$ is the unbiased estimator of the squared maximum mean discrepancy for a kernel bounded by one, and the
large-deviation bound for this estimator with $n$ samples per arm gives both tails with exponent
$\varepsilon^2\lfloor n/2\rfloor/8$ \citep[Theorem~10]{gretton2012kernel}, which rests on Hoeffding's bound for
U-statistics \citep{hoeffding1948class}.

\paragraph{Proposition~\ref{prop:min}.}
Swapping the two arms maps a split to another split with the same value of Equation~\ref{eq:ustat}, because the
estimator is symmetric in the arms when $n_0=n_1$.  The observed split and its swap are distinct and both have
$\D^{(b)}_t\ge\D_t$, so at least two of the $\binom{2n}{n}$ relabelings are counted, and the bound is attained when no other
relabeling reaches $\D_t$.  With random relabelings, the added one in the numerator and denominator gives the smallest
value $1/(B+1)$.  Benjamini--Hochberg makes $r$ discoveries only if $p_{(r)}\le qr/m$, which requires the smallest
attainable $p$-value to be at most $qr/m$.

\paragraph{Answer kernels.}
The exact class kernel is $\mathbf 1[c(y)=c(y')]$ for a canonicalizer $c$, an inner product of indicator vectors over
classes, so it is positive definite with values in $\{0,1\}$.  The test-outcome kernel is the average over the $u$
inputs of exact class kernels on outcomes, a convex combination of positive definite kernels with values in $[0,1]$.  The
Laplace kernel $e^{-|y-y'|/s}$ is positive definite on the real line.  All three satisfy $k(y,y)=1$, as the analysis
assumes.

\section{Configuration and Metrics}
\label{app:config}

Table~\ref{tab:config} collects the configuration of Section~\ref{sec:setup}.  The metrics are defined as follows.
\emph{Accuracy} is exact match under each task's answer kernel, and pass@1 on the official HumanEval tests.
\emph{Eq.\ tokens} is the mean of $T_{\mathrm{eq}}$ per problem.  \emph{Branches per trace} counts expanded branches; \method can give
several to one discovered checkpoint, and a trace without discoveries counts zero.  A checkpoint is an \emph{oracle pivot} if $\Delta_t\ge0.10$ when the two arms are
estimated from 64 complete continuations each; \emph{precision} is the share of selected, non-ambiguous checkpoints that are oracle pivots,
\emph{recall} the share of oracle pivots that are selected, and the realized \emph{discovery FDR} is the share of selected,
non-ambiguous checkpoints that are null.  \emph{Rejection rates without effect} are measured on 10,000 strictly null checkpoints, each built from ten
probes of one original prefix split at random into two arms of five.  \emph{Post-selection reachability} is the share of problems for which a correct leaf exists among the continuations of
the selected checkpoints on a frozen candidate lattice, and the \emph{search gap} is reachability minus accuracy.

\begin{table}[t]
\centering
\small
\setlength{\tabcolsep}{3pt}
\begin{tabular}{ll}
\toprule
Setting & Value \\
\midrule
Generator & Qwen2.5-7B-Instruct \\
Verifier & Qwen2.5-14B-Instruct \\
Tasks & MATH-500, GSM8K-500, \\
 & Blocksworld-500, HumanEval-164 \\
Development sets & 256 problems per task \\
 & (MBPP for HumanEval) \\
Seeds & 3 \\
Budget per problem & 32K eq.\ tokens \\
Checkpoints per trace & at most 8 \\
Probes per arm & $n_0=n_1=5$ \\
Probe length & $H=128$ tokens \\
Probe sampling & temperature 0.7, top-$p$ 0.95 \\
Full expansion & at most 768 tokens \\
Compatibility check & 14B model, up to 3 resamples \\
Placebo splits & all 252, enumerated \\
BH level & $q=0.20$ \\
HumanEval kernel & test outcomes on $u=8$ inputs \\
Bootstrap & 10,000 resamples, stratified \\
\bottomrule
\end{tabular}
\caption{Configuration of the main runs.}
\label{tab:config}
\end{table}

\section{Additional Results}
\label{app:results}

Table~\ref{tab:sweeps} lists the rejection rates behind Figure~\ref{fig:null}, top, where the placebo test stays within half a point
of each nominal level while the plug-in divergence with tuned thresholds rejects four to seven times too often at the lower levels,
and the values behind Figure~\ref{fig:sweeps}, bottom, with the branches per trace for each level and the tokens per problem for each
probe count.

\begin{table}[t]
\centering
\small
\setlength{\tabcolsep}{3pt}
\begin{tabular}{rrr}
\toprule
Nominal level & Placebo test & Plug-in JSD \\
\midrule
1\% & 0.9\% & 7.4\% \\
5\% & 4.7\% & 18.9\% \\
10\% & 9.7\% & 29.6\% \\
20\% & 19.5\% & 43.1\% \\
\bottomrule
\end{tabular}

\vspace{4pt}
\begin{tabular}{rrrrr|rrrrr}
\toprule
$q$ & P & R & Br. & Acc. & $n$ & P & R & Tok. & Acc. \\
\midrule
0.05 & 93 & 31 & 0.5 & 79.2 & 3 & 87 & 19 & 14.3K & 79.1 \\
0.10 & 88 & 47 & 1.0 & 79.6 & 5 & 82 & 63 & 17.6K & 79.9 \\
0.20 & 82 & 63 & 1.7 & 79.9 & 8 & 84 & 72 & 22.4K & 80.0 \\
0.30 & 75 & 72 & 2.4 & 79.8 & 12 & 85 & 78 & 29.6K & 79.8 \\
\bottomrule
\end{tabular}
\caption{Top: rejections on 10,000 strictly null checkpoints, the values behind Figure~\ref{fig:null}.  Bottom: sweeps of the level $q$
and the probes per arm $n$, the values behind Figure~\ref{fig:sweeps}: precision (P) and recall (R) of discoveries in \%, branches per
trace, 7B-equivalent tokens per problem, and average accuracy.}
\label{tab:sweeps}
\end{table}

Table~\ref{tab:budget} breaks down the tokens of \method and the number of discoveries per trace, and gives the
pivot-discovery results of Table~\ref{tab:pivot} per task.

\begin{table}[t]
\centering
\small
\setlength{\tabcolsep}{3pt}
\begin{tabular}{lr|rr}
\toprule
Part & Eq.\ tokens & Discoveries & Traces \\
\midrule
Initial draft & 1.4K & 0 & 38\% \\
Alternatives and probes & 10.4K & 1 & 23\% \\
Branch expansions & 3.2K & 2 & 19\% \\
Fresh drafts & 1.1K & 3 & 12\% \\
Verifier & 1.5K & $\ge4$ & 8\% \\
\midrule
Total & 17.6K & mean & 1.3 \\
\midrule
Task & Precision & Recall & FDR \\
\midrule
MATH & 80\% & 65\% & 19.1\% \\
GSM8K & 84\% & 61\% & 15.8\% \\
Blocksworld & 83\% & 66\% & 17.2\% \\
HumanEval & 81\% & 60\% & 18.3\% \\
Macro & 82\% & 63\% & 17.6\% \\
\bottomrule
\end{tabular}
\caption{Top left: 7B-equivalent tokens of \method per problem by part; the verifier's 1.5K are about 0.75K native 14B tokens.
Top right: share of traces by number of discovered checkpoints.  Bottom: pivot discovery of \method at $q=0.20$ per task on the
diagnostic subset.}
\label{tab:budget}
\end{table}

\section{Implementation}
\label{app:impl}

\paragraph{Probes.}
For each checkpoint, the original-arm probes share the prefix $z_{\le t}$ and the intervention-arm probes share
$z_{<t}$, so both are generated with prefix caching in one batch per trace.  Each intervention-arm probe uses its own
alternative, drawn from the intervention prompt and filtered for compatibility.

\paragraph{Tests.}
Kernel matrices over the $n_0+n_1$ answers of a checkpoint are computed once; each relabeling then sums entries of
the same matrix.  With $n_0=n_1=5$, the 252 relabelings are enumerated; with more probes, $B=999$ random relabelings
are drawn.  The Benjamini--Hochberg step runs per trace after all its checkpoints are tested.

\end{document}